\documentclass[10pt,twoside]{article}
\usepackage[T1]{fontenc}
\usepackage[utf8]{inputenc}
\usepackage[british]{babel}
\usepackage{amsmath,amsthm,mathtools,bm}
\usepackage{txfonts}
\usepackage[paperwidth=6.75in,paperheight=9.75in,
  left=0.72in,right=0.72in,top=0.78in,bottom=0.72in,
  headheight=13pt,headsep=16pt,footskip=23pt]{geometry}
\usepackage{booktabs,tabularx,array}
\usepackage[numbers,sort&compress]{natbib}

\usepackage{graphicx}
\usepackage{microtype}
\usepackage{needspace,float,placeins}
\usepackage{setspace}
\usepackage{enumitem}
\usepackage{titlesec}
\usepackage{fancyhdr}
\usepackage{xurl}
\usepackage{hyperref}
\usepackage{accsupp}
\hypersetup{colorlinks=true,linkcolor=black,citecolor=black,urlcolor=black,
 pdftitle={The Economic and Financial Foundational Ontology: From Economic Claims to Warranted Conclusions},
 pdfauthor={Hicham El Kaissi},pdfsubject={Ontology and epistemic reasoning},
 pdfkeywords={economic ontology, financial knowledge graphs, epistemic reasoning, custodial faithfulness, question framing}}
\renewcommand{\thesection}{\Roman{section}}

\theoremstyle{remark}

\titleformat{\section}[block]{\normalfont\normalsize\centering}{\thesection.}{0.55em}{}
\titlespacing*{\section}{0pt}{16pt plus 3pt minus 2pt}{9pt plus 2pt minus 1pt}
\titleformat{\subsection}[block]{\normalfont\itshape\centering}{\Alph{subsection}.}{0.55em}{}
\titlespacing*{\subsection}{0pt}{13pt plus 3pt minus 2pt}{7pt plus 1pt minus 1pt}
\titleformat{\paragraph}[runin]{\normalfont\itshape}{ }{0pt}{}[.]
\titlespacing*{\paragraph}{0pt}{9pt plus 2pt minus 1pt}{0.5em}
\fancypagestyle{plain}{\fancyhf{}\fancyfoot[C]{\scriptsize\thepage}}
\allowdisplaybreaks[2]
\DeclareRobustCommand{\Amanah}{%
  \BeginAccSupp{method=hex,unicode,ActualText=0041006D0101006E00610068}%
  Am\={a}nah\EndAccSupp{}%
}
\DeclareMathOperator{\proj}{proj}
\begin{document}
\thispagestyle{plain}
{\noindent\footnotesize\itshape Working Paper\hfill December 2026\par}
\vspace*{0.50in}
\begin{center}
{\fontsize{14.3}{17.5}\selectfont The Economic \& Financial Foundational Ontology:\\[1pt]From Economic Claims to Warranted Conclusions\par}
\vspace{0.24in}
{\normalsize By \textsc{Hicham El Kaissi}\footnotemark\par}
\vspace{0.24in}
\end{center}
\footnotetext{Hicham El Kaissi: Independent Researcher, United Kingdom (email: \href{mailto:thekaissihicham@gmail.com}{thekaissihicham@gmail.com}).}
\begin{center}\begin{minipage}{0.88\textwidth}\itshape\noindent
Scholarly synthesis requires separate judgements about whether a source is represented faithfully and what its evidence warrants. The Economic \& Financial Foundational Ontology (EFFO) makes both judgements explicit and executable over reviewed records. It pairs a modular domain ontology with four integrated assessments. The Question X-ray examines commitments embedded in an inquiry. Custodial faithfulness (\emph{\Amanah}) checks whether graphs and answers preserve material source commitments. The epistemic gate assesses a claim for a proposed use within a specified scope. The Answer X-ray traces a synthesis's wording and inferential links back to those decisions. The economics and finance evaluation includes 236 successful repository test executions. Controlled contrasts show that EFFO withdraws independent corroboration when a shared premise is disclosed, restricts uses that depend on a defective encoding and restores the prior decision after a review is corrected. Native replays on passages from published studies apply the same policies to contextual transfer, an exact-zero claim and comparisons between distinct estimands. EFFO makes evidence synthesis auditable and revisable.
\end{minipage}\end{center}
\begin{center}\begin{minipage}{0.88\textwidth}\footnotesize\noindent\textit{Keywords:} knowledge representation, scholarly knowledge graphs, epistemic validation, custodial faithfulness, research synthesis, ontology engineering.\end{minipage}\end{center}
\section{Introduction}
On 30 August 1814, David Ricardo wrote to Thomas Robert Malthus, \textquotedblleft I sometimes suspect that we do not attach the same meaning to the word \textquoteleft demand.\textquoteright\textquotedblright{} Ricardo imagined England's imports of port wine falling from 5,000 to 4,500 pipes while the total amount paid doubled. Had demand risen or fallen? A merchant counting casks and a merchant recording receipts could agree on every transaction and still give opposite answers \cite[p. 42, letter XVIII]{r1}.

Indexing the correspondence under \emph{demand} brings the observations together. A judgement of disagreement requires identifying what each observation measures. Even studies that estimate the same quantity from different data may share an assumption about what their estimates identify. Research synthesis therefore needs a record of both the finding and the grounds for each proposed use.

Human inquiry is fallible. Observation is partial, and prior commitments and the framing of a question can shape interpretation. Even a judgement of frequency can depend on which examples come readily to mind \cite{tversky-kahneman}. A researcher may take a working assumption as established, infer a general pattern from a restricted population, or treat a plausible mechanism as an identified cause. AI systems can carry forward blind spots in the material they learn from or retrieve. Biases recoverable from learned language representations illustrate one route by which human judgements can enter computational systems \cite{caliskan}. Further errors can arise during encoding or synthesis, for example when a system replaces a study's measured population or discards the condition under which a result holds.

Making perspectives, assumptions and evidential limits explicit gives readers a basis for examining and revising the judgements they affect. This requires preserving the role of each statement in context. A proposition is the content of a claim. An assertion records someone's position towards that content. A model assumption is adopted for an application, an observation records what was measured, a hypothesis proposes an account for examination, and an evidential warrant specifies grounds for a proposed inference. The same proposition can play different roles across settings. Epistemic warrant concerns the grounds available for a use in a given scope. Truth is a separate question about the proposition.

The research question is \emph{How can an executable knowledge representation preserve the material commitments and epistemic status of research claims, assess what conclusions their recorded grounds warrant, and make those assessments open to scrutiny and revision?} The Economic \& Financial Foundational Ontology (EFFO) integrates a domain ontology with executable policies for those decisions. The Question X-ray examines the inquiry's presuppositions, adopted premises and hypothetical stipulations. Custodial faithfulness (\Amanah) assesses what the graph and answer preserve from their sources, including assumptions and objections that may later prove decisive. The epistemic gate evaluates the grounds for attribution, causal inference, independent corroboration and other proposed uses. The Answer X-ray traces each decision and its qualifications to particular wording and inferential links.

EFFO takes the proposed use of a claim as the unit of assessment. It evaluates reviewed records, identifies the decisive grounds or missing requirements, and returns the qualifications that the answer must retain. This design connects question framing, source representation, inference and reporting in a single reviewable workflow. We develop and test it in economics and finance, where shared assumptions and differences in measurement often determine whether results can be combined. The paper makes seven contributions.

\begin{enumerate}[leftmargin=*,label=\arabic*.,itemsep=3pt,topsep=4pt]
\item \textbf{A shared economic and financial vocabulary.} Common parent classes connect specialist concepts across fields. One query retrieves parameter specifications from growth theory and financial networks while retaining each model's terminology.

\item \textbf{Model-specific inference.} Model lineage records what changed between specifications. An application identifies which conclusions depend on the affected premises. A change of technology can preserve a production theorem while removing the grounds for applying it at a particular price.

\item \textbf{An executable epistemic gate.} The guardian records authority, challenges and reliance. The gate evaluates a finding for a specified use and scope. It can license attribution while withholding independent corroboration and identify the shared premise on which that difference turns.

\item \textbf{Passage-level comparison of economic meanings.} EFFO links each author's use of a term to its referent and measure. A comparison record identifies whether the passages support a joint conclusion for the proposed use.

\item \textbf{The Answer X-ray.} The audit traces a sentence and its inferential links to the sources, assumptions and qualifications that warrant its wording. It identifies the point at which a synthesis draws a stronger conclusion than its grounds support.

\item \textbf{Question examination.} The Question X-ray evaluates reviewed commitments of an inquiry against their grounds, preserving the original wording and distinguishing presuppositions from hypothetical stipulations.

\item \textbf{Custodial faithfulness.} \Amanah{} assesses whether a graph or answer preserves its reference's material commitments. The gate withholds uses that depend on a material encoding defect identified by an applicable review.
\end{enumerate}

The evaluation combines formal conformance checks, matched graph contrasts and passage-linked cases. The contrasts identify the records that change a decision and show which independently supported uses survive. Published cases connect these decisions to actual research passages.

\section{Related work and research gap}
\subsection{Financial ontologies and economic claim graphs}
OntoFINE develops a network of reference ontologies for finance and economics grounded in the Unified Foundational Ontology. Its analyses of money, value, trust, risk, and exchange show how a common conceptual foundation can support specialist accounts of related phenomena \cite{r2}. The Financial Industry Business Ontology (FIBO) gives financial institutions shared definitions of entities, agreements, and instruments for interpreting business data \cite{r3,r4}. Within accounting, Blums and Weigand consolidate the treatment of economic exchanges in COFRIS and evaluate it against competency questions and financial reporting frameworks \cite{r5}. These projects address questions of identity and interpretation that arise whenever financial records are combined. An obligation defined by a contract and a settlement discharging that obligation, for example, describe distinct aspects of one economic relationship.

Economic research adds another object to this picture: the claim made about a relationship. Garg and Fetzer construct paper-level graphs for more than 44,000 NBER and CEPR working papers and distinguish general claims from relationships documented using causal inference methods \cite{r6}. Their representation makes it possible to study the evolution of causal narratives across a literature. EFFO addresses the subsequent decision faced by a researcher reusing one of those findings. A paper's identification strategy and the reuse of its data can affect what the two papers jointly establish. EFFO makes the proposed use of their conclusion an object of assessment.

\subsection{Evidence, argumentation, and context}
Scientific knowledge representation provides several foundations for this task. Micropublications connects scientific claims with supporting data, methods, and challenges \cite{r7}. The Scientific Evidence and Provenance Information Ontology (SEPIO) represents claims and the lines of evidence bearing on them \cite{r8}. PROV-O describes derivations, activities, and agents \cite{r9}. The distinction between testimony and grounds for accepting its content gives this separation an epistemological rationale \cite{r10}. In an economic review, a common data origin can be relevant to replication even when the provenance of both papers is fully documented. A review must specify the conclusion for which that origin matters.

Carneades evaluates the acceptability of statements under explicit proof standards and distinguishes ordinary premises, assumptions and exceptions \cite{r11}. Contextualized Knowledge Repositories organise OWL knowledge bases by context and formalise how knowledge propagates between them \cite{r12}. EFFO draws the corresponding distinctions at the level of economic practice. An attribution is assessed against a source version, a theoretical conclusion against premises adopted in a model, and a transfer against a source result and evidence for the bridge to the target setting. The same proposition can therefore receive different decisions according to the use proposed for it.

\subsection{Measurement and comparison across studies}
The Open Research Knowledge Graph supports structured comparisons by mapping related contributions and their properties \cite{r13}. Putting two results under a common property prepares them for comparison. Adcock and Collier's account of measurement validity explains why the interpretation still depends on the relationship among the concept, its operationalisation, and the observations obtained \cite{r14}. A spending series and a volume series can each describe activity in a wine market, yet provide different answers to a question about physical purchases. EFFO binds the comparison to the two passages, the quantities they denote, and the particular inference being considered.

The same distinction matters once studies agree on the quantity measured. Manski separates what the distribution of observed data identifies from what follows only under maintained assumptions \cite{r15}. Lawlor, Tilling and Davey Smith argue for triangulating approaches whose principal sources of bias differ \cite{r16}. For a synthesis, the question is therefore whether the second approach still gives grounds for the conclusion if a key assumption of the first fails. EFFO can record that two studies use different datasets and yet rely on one proxy for an unobserved quantity. A dependence review can then identify the conclusion to which that common premise matters.

Sensitivity analysis quantifies how conclusions depend on possible confounding \cite{r17}. Transportability theory asks when an effect can be identified in a target population using evidence obtained elsewhere \cite{r18}. EFFO preserves the results of such investigations with the finding. A reviewer can trace a proposed transfer to the source and target settings, the premise connecting them, and the diagnostic used to examine it.

\subsection{Positioning the assessment task}
Table~\ref{tab:position} identifies the assessment task and records used by each approach. Ballesteros-Jerez et al. \cite{ballesteros} distinguish admission to semantic memory from eligibility to serve as evidence in a later update. EFFO addresses reuse in scholarly synthesis. Its distinctive contribution is an executable link from the commitments of a question and the fidelity of a source representation to a scoped use decision and the wording that expresses it. One assertion can thus support attribution while its use as corroborating evidence remains unresolved.

\begin{table}[htbp]
\centering\small
\caption{Representations and assessment tasks in the cited designs.}
\label{tab:position}
\begin{tabularx}{\linewidth}{@{}>{\raggedright\arraybackslash}p{0.21\linewidth}>{\raggedright\arraybackslash}p{0.30\linewidth}>{\raggedright\arraybackslash}X@{}}
\toprule
Approach & Principal records & Task addressed \\
\midrule
PROV-O \cite{r9} & Entities, activities, agents and their provenance relations & Describe origin, attribution and derivation in interoperable provenance records. \\
Micropublications and SEPIO \cite{r7,r8} & Claims, supporting or challenging material, lines of evidence and provenance & Represent scientific arguments and relate a claim to its evidential basis. \\
Carneades \cite{r11} & Arguments, premise types, dialectical status and proof standards & Assess acceptability by issue under a stated proof standard and allocation of burdens. \\
ORKG \cite{r13} & Scholarly contributions and mapped properties & Compare structured contributions across papers. \\
Ballesteros-Jerez et al. \cite{ballesteros} & Stored events, discrepancy criteria, generated proposals and their provenance & Check evidence for a memory discrepancy and control when generated content can serve as later evidence. \\
EFFO & Reviewed question commitments, source fidelity, warrants, scoped use requests and registered readings & Assess uses of research claims and trace decisions to the grounds and wording that depend on them. \\
\bottomrule
\end{tabularx}
\end{table}

\paragraph{External alignment} EFFO 1.1.0 defines its own terms for source versions, evidential warrants, and financial obligations. Its 372-module import closure contains no imports of PROV-O, SEPIO, or FIBO and no axioms or mapping triples that link EFFO classes or properties to theirs. Four module headers cite the PROV-O specification through \texttt{rdfs:seeAlso}. Those links document a design reference. For example, provenance of a dataset and dependence between two warrants are separate questions in EFFO: establishing that the same source was used can change a corroboration decision while both source attributions remain valid. Keeping external ontologies outside EFFO's import closure makes its classification independent of revisions to those ontologies, while allowing applications to supply mappings in a separate ontology and check the combined axioms for consistency.

\section{Ontology engineering method and requirements}
\subsection{Competency questions}
We specify the intended behaviour of EFFO through competency questions, an established method for relating an ontology's scope to the queries it should support \cite{r19,r20}. Each question identifies the information that should persist when a graph is retrieved, compared with another graph, or used to draw a conclusion.

CQ1. Cross-domain retrieval. Which specialist parameters from growth theory and financial network models can a single query retrieve, and which specialist types remain visible?

CQ2. Model scope. For a given application of a theorem, which premises are adopted, which are rejected, and which still await assessment?

CQ3. Evidential use. What additional grounds allow two source reports to count as independent corroboration or allow a result to transfer to another setting?

CQ4. Comparability. When two studies use the same expression, do their passages and measures support a joint claim of agreement or contradiction?

CQ5. Expression. Which words or inferential links in a proposed synthesis depend on a source attribution, model assumption, or comparison condition?

CQ6. Custodial faithfulness. Can the system distinguish fidelity of encoding and reporting from the warrantedness of a proposed use?

CQ7. Inquiry. Can the system distinguish unsupported presuppositions from assumptions and hypothetical stipulations while preserving the original question?

CQ8. Connected assessment. Can the question, encoding, gate and reporting checks identify distinct defects while retaining independent conclusions?

\subsection{Construction and validation}
The first design decision concerns the level of generality at which a query should operate. When objects in different branches play the same research role, EFFO supplies a parent class that expresses that role. The specialist class carries the distinctions required within its own branch. For instance, a query about model parameters can span a growth model and a bank-repayment model. A question about the calibration of either parameter still calls for the model-specific type. The criterion for introducing a common parent is the shared interpretation of the query.

The second decision concerns when a relation requires a record of its own. An economic actor can be classified directly as an entity. By contrast, assessing whether a rule applies involves a model, a context, a candidate conclusion, and assessments of the required premises. Giving the application its own identifier lets two applications share a theoretical result and differ on the assumption that matters. The same design choice gives a source assertion, a judgement about the meaning of a passage, and a review of evidence their own identities. It also establishes a route for revision: changing a premise assessment has a traceable effect on the application that uses it.

The third design decision assigns each competency question to a formal check. OWL~2~DL supports class subsumption and consistency checking under open-world semantics \cite[sec. 2.5]{r21}. We use HermiT for OWL reasoning \cite{hermit} and SHACL to validate the submitted graph against specified constraints \cite{r22}. The epistemic gate applies a separate policy to reviewed records and returns an unresolved decision when those records lack the required grounds. A graph can supply policy-relevant types directly or materialise them by inference. Section~\ref{sec:evaluation} tests how decisions change when a premise, a source interpretation or a qualification changes.

\section{The EFFO ontology}
\paragraph{Contextual knowledge model} EFFO represents a contextualised atomic assertion through seven semantic components,
\[F=(s,p,o,\tau,\pi,\kappa,\varepsilon).\]
The subject \(s\), predicate \(p\) and object \(o\) give the atomic content. Temporal context \(\tau\) distinguishes the period for which a claim holds from the dates of observation, publication or recording. Provenance and intellectual attribution \(\pi\) identify the source and credit the contribution. Applicability \(\kappa\) specifies the population, assumptions and conditions under which the claim holds. Epistemic status and uncertainty \(\varepsilon\) capture such distinctions as an author's stance towards a proposition and the uncertainty attached to an estimate.

These seven components are semantic roles. Each RDF statement still has its usual three positions, and one contextual component can span many linked statements. For example, provenance can lead from an assertion to a passage in a particular source version and from that version to its contributors. Each assertion links to a \texttt{Proposition} with its own expression and any truth-relevant validity or applicability conditions. The expression may be an atom or a compound, such as a conjunction or implication. An \texttt{AtomicContent} record identifies a subject resource, a predicate designator and either an object resource or a literal. Representing this expression lets EFFO record what an author claimed while leaving the truth of the economic relationship open.

\begin{figure}[!ht]
\centering
\includegraphics[width=\linewidth]{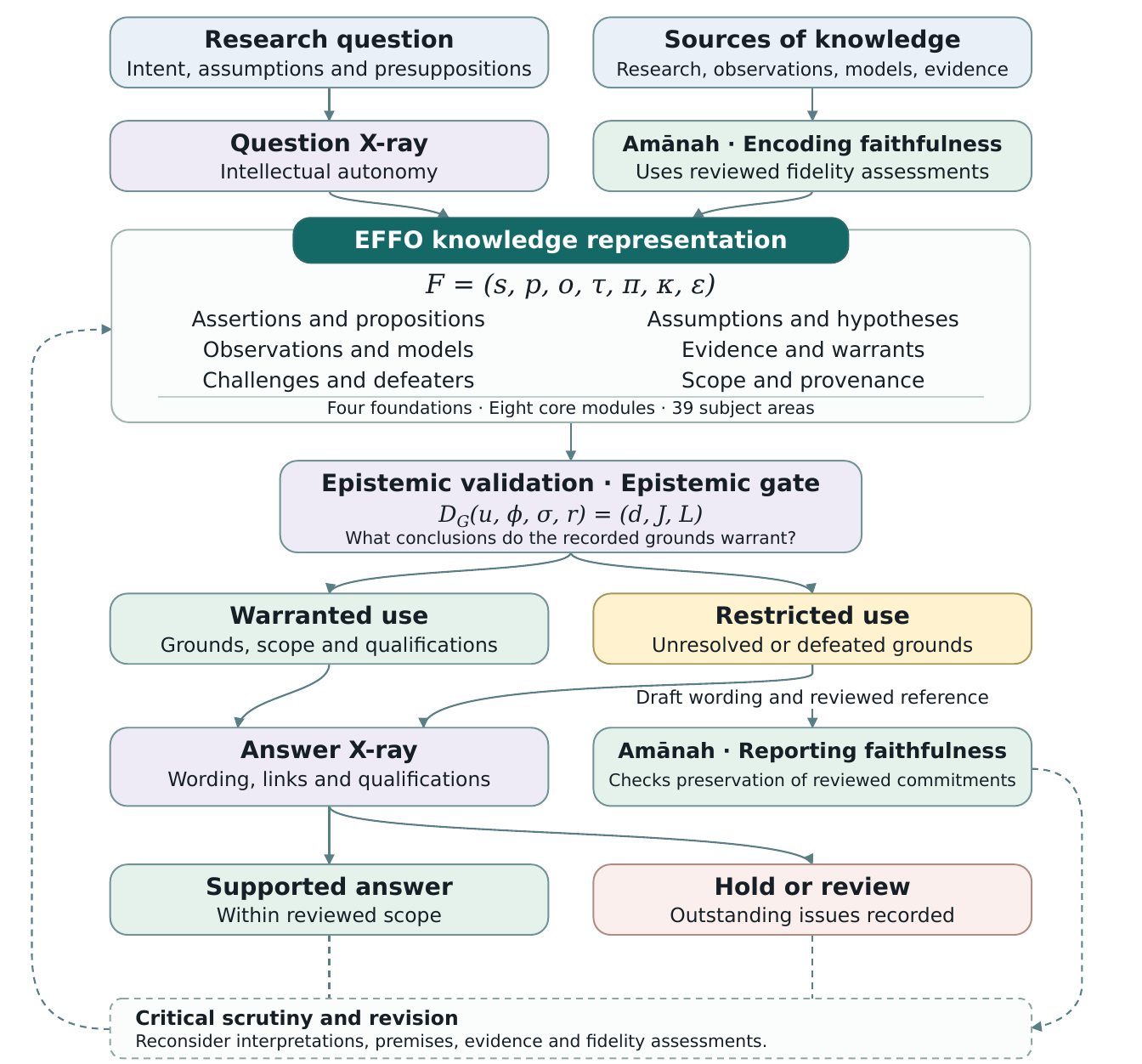}
\caption{EFFO knowledge representation and epistemic assessment. The Question X-ray and Answer X-ray can be invoked separately. Encoding faithfulness uses reviewed fidelity assessments. Reporting faithfulness checks the preservation of reviewed commitments and is recorded separately from the Answer X-ray's release decision. Dashed paths indicate reviewer-led scrutiny and revision.}
\label{fig:architecture}
\end{figure}

Figure~\ref{fig:architecture} places the reviewed use of content within the extended inquiry architecture. Several assertion records can point to one qualified proposition while preserving each source's provenance and stance. Changing a truth-relevant period or population can change the proposition itself. For a proposed use in a particular scope, the epistemic gate inspects the supporting records and returns its decision, grounds and qualifications. The Answer X-ray connects a span of text to a registered reading and checks whether its wording retains those qualifications and whether its inferential links have support.

\subsection{Foundations, economic core, and specialist domains}
Four foundation modules supply distinctions used throughout the ontology. The entity foundation distinguishes persistent entities, occurrences, information artefacts, and information content. A source version is an identifiable artefact, whereas a proposition is content that can recur in different artefacts. The relation foundation provides for relationships with participants and for roles assigned in context. The context foundation includes temporal qualifications, model specifications, source versions, and provenance records. The epistemology foundation connects assertions to their propositional content and represents the scientific role that a proposition plays in a particular setting. An observation reported in one study can thus supply a premise in another while each use retains its own identity.

Eight substantive core modules cover agents, activities, decisions, instruments, resources, rights and obligations, measurement, and value and money. They give specialist graphs common points of reference. For instance, an \texttt{Economic\allowbreak Measurement\allowbreak Record} can identify its subject, measurement basis, time, and context. For a bank, the closing loan balance and the value of new loans advanced during the year can share an institution and currency. The former is a stock at an instant and the latter is a flow accumulated over an interval. EFFO declares the two measurement classes disjoint. A stock--flow reconciliation can then relate opening and closing stocks to flows and adjustments. It preserves exactly the distinction that one needs to explain a change in a balance sheet.

The domain modules develop these common commitments where the economic question requires finer distinctions. The labour vocabulary, for example, distinguishes a wage specification, a pay observation, and an assessment of wage inequality. A posted wage schedule, an estimate from payroll records, and a finding about the dispersion of earnings can therefore concern the same workforce while supporting different enquiries. Financial-network models distinguish a liability structure, a candidate payment vector, and the review of a computation. These are examples of the depth supplied by specialist modules and of the common value of identifying the kind of object each economic statement concerns.

The 1.1.0 ontology comprises 372 modules, including 296 specialist modules across 39 subject areas. The release declares 1,905 named classes, 493 named object properties, and 251 named datatype properties. Together these three vocabulary categories account for 2,649 terms. Of the named classes, 1,884 have a named parent in the same graph. There are 1,942 direct subclass links between named classes and 223 distinct pairs of named classes explicitly declared disjoint. The schema also includes five explicitly typed OWL restrictions. These commitments support different operations: a shared parent supports cross-domain retrieval, disjointness exposes a category error, and a property restriction identifies a relation that an instance must satisfy.

The two 1.1.0 distributions give different triple counts for an identifiable reason. The union of the 372 modules contains 14,797 distinct triples, of which 2,693 describe module headers and imports. The consolidated ontology contains 12,107 triples, including three ontology-header statements. Removing these statements from each representation leaves 12,104 triples in each. An RDF graph-isomorphism check confirms that their contents agree up to the naming of blank nodes.

EFFO~1.2.0 adds two modules to the 1.1.0 import closure. The three new classes are \texttt{Faithfulness\allowbreak Assessment}, \texttt{Question\allowbreak Record} and \texttt{Question\allowbreak Assessment}. The object properties \texttt{assessment\allowbreak Reference} and \texttt{assessment\allowbreak FailureMode} connect an assessment to its reference and failure mode. The datatype property \texttt{questionText} records the question's wording. The resulting vocabulary contains 1,908 classes, 495 object properties and 252 datatype properties (2,655 terms). For the extended snapshot, the offline export and standalone distribution are isomorphic as RDF graphs.

\subsection{How specialist domains extend the economic core}
A reserve estimate, a report of smart-contract execution, and a measure of health outcomes are all information about an economic subject. Each field must also say what kind of information it has. In insurance, the distinction turns on the valuation date and the claims still to emerge. In digital finance, it turns on whether the record describes program logic, reports an invocation, or identifies an execution event. In health economics, the same intervention can occupy the candidate role in one comparison and the reference role in another. The domain modules retain these distinctions in classes and properties that a researcher can query.

Across these modules an account provides a contextual description, a specification sets out a rule or design, a hypothesis proposes an explanation, and an assessment records an evaluation. These recurring roles make the vocabulary easier to navigate. Formal inferences depend on the classes, properties, and axioms declared for each record. For instance, the health comparison module defines separate properties for the candidate and reference alternatives. Reversing those roles changes the question that the comparison answers, even though the graph contains the same two interventions.

\begin{table}[htbp]\centering\small\setlength{\tabcolsep}{3pt}\caption{Selected specialist domains and economic distinctions in EFFO 1.1.0.}\label{tab:domains}

\begin{tabular}{@{}>{\raggedright\arraybackslash}p{0.2\linewidth}>{\raggedright\arraybackslash}p{0.39\linewidth}>{\raggedright\arraybackslash}p{0.35\linewidth}@{}}\toprule
Domain & Examples & Question\\\midrule
Digital finance & Smart-contract code, execution account and occurrence; liquidity pools and central bank digital money & Program specification, report or execution event?\\
Actuarial science & Claims development observation, unpaid claim estimate, reserve adequacy; mortality improvement & Observed amount or projected payments?\\
Behavioural economics & Attention allocation, heuristic procedure, belief revision & Information attended to, choice rule or belief change?\\
Law and economics & Contract terms, performance and remedies & Agreement, performance or remedy?\\
Health economics & Candidate and reference alternatives, costs and outcomes & Which comparator and outcome measure?\\
\bottomrule\end{tabular}\end{table}

\subsection{Cross-domain queries and economic distinctions}\label{sec:cross-domain}
The class \texttt{Model\allowbreak Parameter\allowbreak Specification} has direct subclasses for growth and financial network models. The growth classes are \texttt{Solow\allowbreak Growth\allowbreak Parameter} and \texttt{Ramsey\allowbreak Parameter}. The financial network class is \texttt{Financial\allowbreak Network\allowbreak Strategic\allowbreak Bank\allowbreak Parameters}. A query for parameter specifications can therefore retrieve records from all three models. The returned specialist types distinguish the economic roles of those parameters. A second alignment places the Ramsey and Diamond Euler conditions under a common optimality-condition class. One can ask which models specify an optimality condition, then inspect the condition in each model. The common parent supplies the reason for joint retrieval. Each model retains its own equation and parameter semantics.

In finance, the distinction between a calculation and a payment carries additional formal force. In EFFO's representation of the Eisenberg--Noe clearing model \cite{r23}, a model is associated with a liability snapshot. A candidate vector is linked to that model, and a proposed payment for one bank can be linked to the vector. These intermediate records make it possible to ask which liabilities underlie a calculated payment and which candidate was reviewed. EFFO declares the candidate-vector class disjoint with \texttt{Payment\allowbreak Activity}. A ledger may subsequently report a settlement equal in amount to the candidate payment. The graph can represent the numerical agreement while preserving the identities of the calculation and the event. Treating the vector itself as a payment activity would violate the disjointness axiom.

Let \(C\), \(M\), \(I\), \(S\) and \(A\) denote the clearing candidate, clearing model, information content, liability snapshot and payment activity classes, respectively. Let \(m\) link candidates to models and \(\ell\) link models to snapshots. In description logic notation, the ontology entails

\begin{equation}\label{eq:clearing-axioms}
 C\sqsubseteq I\sqcap(\exists m.M),\qquad
 M\sqsubseteq\exists\ell.S,\qquad
 C\sqcap A\sqsubseteq\bot.
\end{equation}
The first two inclusions specify the kinds of entities to which a candidate and its model must be related. Under open-world semantics the model or snapshot may exist without a named witness in the submitted graph. A curator who needs to identify the underlying liabilities can record the two links explicitly and trace the candidate to a particular snapshot. The third inclusion expresses disjointness. No individual can be both a clearing candidate and a payment activity. These constraints illustrate how a shared vocabulary can make a concrete financial distinction available to a reasoner.

\subsection{What an insurer has paid and what it expects to pay}\label{sec:reserving}
At the end of the second development year, an insurer records cumulative gross paid claims of \pounds{}600,000 for one accident-year cohort. What is the estimate of claims still to be paid on that cohort? The question requires a valuation basis and an assumption about development from the observation date to ultimate settlement. Using a paid-to-ultimate factor is one established way to construct the projection \cite[ch. 7]{r24}. With an assumed factor of 1.25, the gross undiscounted ultimate estimate is \pounds{}750,000 and the unpaid estimate is \pounds{}150,000. With a factor of 1.40, the corresponding estimates are \pounds{}840,000 and \pounds{}240,000. The entire \pounds{}90,000 difference in projected unpaid claims comes from the development assumption. The payment history is the same.

EFFO represents the cumulative figure as a \texttt{Claim\allowbreak Development\allowbreak Observation\allowbreak Account} and gives the two projections separate model records. Each ultimate and unpaid estimate links to the same observation and valuation basis and to the model that produced it. A query can therefore retrieve both estimates for a given model or hold the observed history fixed and compare estimates across models. The released schema declares an \texttt{Unpaid\allowbreak Claim\allowbreak Estimate} disjoint with \texttt{Payment\allowbreak Activity}. An attempt to classify the projected \pounds{}240,000 as an actual payment by giving the estimate both types would violate that axiom. A subsequent settlement would have its own identity in the graph.

\subsection{Two mechanisms of systemic risk}\label{sec:risk-mechanisms}
\paragraph{A shortfall transmitted through interbank obligations} Consider three banks in a one-period clearing system. Bank A owes B 80, and B owes C 80. These are the only liabilities due. C is the terminal creditor. Payments respect limited liability, each debtor pays as much as its available resources permit, and there is no new funding or bankruptcy cost. Let \(a,b\geq 0\) denote the outside cash of A and B, respectively, and let \(p_{ij}\) be the amount bank \(i\) pays bank \(j\). The clearing payments satisfy

\begin{equation}\label{eq:clearing-payments}
p_{\mathrm{AB}}=\min\{80,a\},\qquad p_{\mathrm{BC}}=\min\{80,b+p_{\mathrm{AB}}\}.
\end{equation}
When \(a=80\) and \(b=10\), both obligations clear at par. Reducing A's cash to 60 lowers its payment to 60. B now has 70 and pays C 70. The shock of 20 at A therefore leaves C short by 10. Holding A's shock fixed and raising B's outside cash to 20 restores full payment to C, even though A still pays only 60. The liability network is identical in the three cases. B's buffer determines how far the shortfall travels.

In EFFO the contractual amounts belong to the liability snapshot. A candidate vector belongs to the clearing model for that snapshot. A bank's \texttt{Financial\allowbreak Network\allowbreak EN\allowbreak Node\allowbreak Payment} record can identify the candidate and record outside cash, computed incoming payments, outgoing liabilities, and proposed payment. These distinctions let a reviewer trace C's shortfall back through B to the changed input at A. A later settlement report can concern these same obligations and amounts while retaining its source and date. The model result answers a counterfactual question about propagation. An account of realised contagion requires evidence about what happened at the banks.

\paragraph{Common repricing and sale-induced spillovers} Consider two banks that hold the same asset and have no bilateral loan. In both scenarios A sells four units, B retains 20 units, and the asset's price falls from 100 to 95. B records a mark-to-market loss of 100. Price-mediated contagion is a plausible explanation when a bank's sales depress prices and impose losses on other holders, a mechanism studied by Greenwood, Landier, and Thesmar \cite{r25}. Let \(q_A\) be the number of units A sells and \(P_1\) the resulting unit price. The price equation is \(P_1=100-\delta-\lambda q_A\), where \(\delta\) is the price decline without the sale and \(\lambda\) is the additional price decline per unit sold. Within each scenario, the no-sale calculation sets \(q_A=0\) and leaves both coefficients and B's position fixed. With \((\delta,\lambda)=(5,0)\), B would lose 100 even if A sold nothing. With \((\delta,\lambda)=(3,0.5)\), B would lose 60 without the sale and 100 with it. The modelled loss attributable to A's sale is thus 0 in the first case and 40 in the second. The observed sale, terminal price and B's total loss coincide.

A \texttt{Shared\allowbreak Exposure\allowbreak Account} describes the joint holding. An \texttt{Asset\allowbreak Sale\allowbreak Account} records the reported or modelled sale. The specific hypothesis about price feedback has its own class, \texttt{Asset\allowbreak Sale\allowbreak Price\allowbreak Feedback\allowbreak Hypothesis}. Its parent is \texttt{Systemic\allowbreak Stress\allowbreak Transmission\allowbreak Hypothesis}. A query can therefore retrieve this mechanism with other transmission hypotheses and still identify the asset-sale channel. A review of the causal conclusion must go further and establish why the price would have differed in the absence of A's sale. Bank-level exposures suffice to calculate the loss from a given price. The price decline of five is one calibration target for two parameters. EFFO distinguishes this target from each fitted pair through its \texttt{Financial\allowbreak Calibration\allowbreak Target\allowbreak Account} and \texttt{Financial\allowbreak Calibrated\allowbreak Parameter\allowbreak Account}. Both pairs fit the observed price exactly. Discriminating between their spillover estimates requires evidence about the price change that would have occurred without the sale.

\subsection{Source assertions, propositions, and warrants}
The contextual model also distinguishes reporting a claim from deriving it or offering evidence for it. Consider the proposition that technique \(T\) minimises the cost of producing \(q\) units at prices \(\boldsymbol{w}\). An \texttt{Assertion\allowbreak Record} identifies the passage in which an author states it. A rule-application assessment identifies the model, the applicable rule and the premises needed to derive it. An inferential warrant records the grounds offered for accepting it in a particular context. The three records share a proposition, so a researcher can retrieve them together and examine each on its own terms.

Suppose a review finds that an input price in the underlying evidence was measured incorrectly. The reviewer can challenge that ground of the warrant and identify the empirical inference affected. The source assertion still records what the author wrote. The model application can also be assessed at the prices it stipulates. Targeting the objection in this way preserves both the point of disagreement and the grounds that remain available.

\subsection{Model lineage and the structure of an equation}\label{sec:model-lineage}
Let \(C\) denote total cost, \(Q\) output, \(v\) variable cost per unit and \(F\) fixed cost. The two specifications are

\[C=vQ\quad\text{(original)},\qquad C=vQ+F\quad\text{(revised)}.\]
EFFO records the two specifications in an \texttt{Economic\allowbreak Model\allowbreak Lineage}. A revision identifies the parent and child models, and an \texttt{Economic\allowbreak Equation\allowbreak Change} points to the expression records before and after the edit through two distinct qualified roles. Each expression record identifies its model context, free symbols, and root. The property \texttt{mathematical\allowbreak Expression\allowbreak Record\allowbreak Root} links the record to the root of its abstract syntax tree. From that root, ordered operands lead to the left and right sides of the equality. In the revised tree the right side adds \(F\) to the original product. The model comparison identifies zero fixed cost (\(F=0\)) as the condition for agreement. With \(v=2\) and \(Q=3\), both trees yield 6 when the fixed cost is zero. At \(F=4\), the original tree still yields 6 and the revised tree yields 10. The two trees and their comparison record identify the edit and the condition under which the predictions coincide.

All symbols in this example are free. A formula can also introduce a bound variable. Its binder node identifies a body. The \texttt{mathematical\allowbreak Expression\allowbreak Bound\allowbreak Symbol} property links the binder to the symbol it introduces. This distinction records which occurrences belong to the scope of the binder.

\subsection{A theorem in two production settings}
Consider a firm producing a fixed output \(q>0\) with nonnegative input quantities \(x_1,x_2\) and strictly positive prices \(\boldsymbol{w}=(w_1,w_2)\). Suppose a bundle is feasible when \(\sqrt{x_1x_2}\ge q\). Expenditure satisfies \(w_1x_1+w_2x_2\ge 2\sqrt{w_1w_2x_1x_2}\). At the minimum, \(w_1x_1=w_2x_2\) and \(x_1x_2=q^2\). The cost function and conditional factor demand are therefore \begin{equation} c(\boldsymbol{w},q)=2q\sqrt{w_1w_2},\quad \boldsymbol{h}(\boldsymbol{w},q)=\left(q\sqrt{w_2/w_1},q\sqrt{w_1/w_2}\right).\end{equation}
At \(q=12\) and \(\boldsymbol{w}=(4,9)\), the optimal bundle is \((18,8)\) and expenditure is 144. The price gradient recovers both conditional input demands, \(\nabla_{\boldsymbol{w}} c(\boldsymbol{w},q)=\boldsymbol{h}(\boldsymbol{w},q)\). This is the differentiable form of Shephard's lemma \cite[pp. 545--546, Lemmas 3--4 and p. 555, Corollary 2.2]{r26}.

\begin{figure}[htbp]\centering\includegraphics[width=\linewidth]{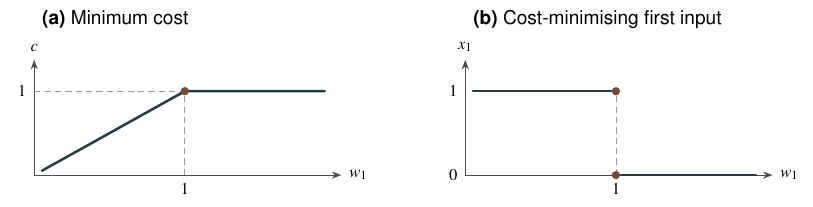}\caption{Minimum cost and factor demand for two indivisible techniques, with $q=w_2=1$. At the price tie the cost function has a kink; only the two filled endpoints minimise cost.}\label{fig:production}\end{figure}

Now suppose the firm can produce \(q\) units with either of two indivisible techniques, using \((q,0)\) or \((0,q)\), with free disposal. The cost function \(q\min(w_1,w_2)\) takes the lower of the two expenditure levels. At a price tie, both bundles minimise cost. Holding \(w_2\) fixed, the left derivative with respect to \(w_1\) equals \(q\) and the right derivative equals zero. The demand correspondence at the tie is exactly \(\{(q,0),(0,q)\}\). Away from the tie, the cheaper technique is unique and the derivative exists locally. Figure~\ref{fig:production} locates the difference in the application of the theorem at a particular price vector.

EFFO represents factor demand as a model-scoped specification that can accommodate multiple optimal inputs. A \texttt{Production\allowbreak Rule\allowbreak Application} specialises the assessment of a conditional rule application. The differentiability premise, price setting, rule, and proposed conclusion therefore attach to an identifiable application. In the smooth technology the cost function is differentiable at the stated prices. At the tie a reviewer can record its rejection. A third graph can express that the premise still awaits assessment. In each case the general theorem remains available to other models and settings. A finite, model-scoped reasoner can also chain expressly nominated rules from adopted premises and return their dependencies. The derivation determines whether differentiability holds at the specified prices. The graph records that assessment and makes its consequences queryable.

These distinctions determine the inputs to the epistemic gate. To report that an author applied the lemma, a reviewer follows the assertion to the source. To present the derivative as a model result, the reviewer follows the application to its premises and setting. Those two uses can concern exactly the same mathematical proposition. A statement that the firm purchased the calculated inputs introduces a further proposition about an observed choice and requires grounds for that event. The architecture specifies where each kind of ground is recorded and gives an executable review a definite question to answer.

\section{Epistemic assessment and answer auditing}
What a paper reports, what follows within its model, and what a reader can infer about an economy are three questions about the same research. EFFO's epistemic layer gives each question its own record. An assertion records the author's stance. An uncertainty description identifies the estimate or judgement it qualifies. Both belong to the epistemic component (\(\varepsilon\)) of the contextual representation. A warrant links evidence and premises to the inference they support. A challenge can target any one of those grounds. The gate examines the records relevant to a particular use, and the Answer X-ray checks whether the wording retains the resulting qualifications. Two accounts may fit every recorded observation. A reviewer can identify the premise on which they diverge and specify what new evidence would distinguish them.

\paragraph{From reviewed records to decisions}
Reviewers supply or approve question interpretations, passage meanings, fidelity judgements and evidential assessments, including their sources and scope. The Question X-ray evaluates nominated presuppositions against the reviewed graph. The gate checks which assessments apply and whether the recorded grounds meet its policy for the proposed use. The Answer X-ray evaluates registered readings or reviewed paraphrases against the resulting decisions and qualifications. It returns unmatched wording for interpretation. The two X-rays can be invoked separately over the same records.

\subsection{Guardian oversight and reliance}\label{sec:guardian}
Who was in a position to establish a claim, and who subsequently relied on it? EFFO's guardian module gives these questions separate records. A programme register can document payment of a subsidy. A \texttt{Guardian\allowbreak Authority\allowbreak Scope} identifies that source version and the proposition within its remit. A public agency may use a study's estimate of the subsidy's employment effect when preparing its budget. A \texttt{Guardian\allowbreak Reliance\allowbreak Record} identifies the agency, the proposition it used, and the decision concerned. A reviewer of an agent-assisted synthesis can thus distinguish the register's authority over payments, the study's evidence about employment, and the agency's reliance on the estimate. A \texttt{Guardian\allowbreak Inference\allowbreak Challenge} identifies the particular warrant under objection. Its linked \texttt{Candidate\allowbreak Defeater\allowbreak Record} can distinguish a challenge to the evidence from a rebuttal of the conclusion. In the worked graph, possible miscoding challenges one of two warrants for the employment effect. The gate leaves the causal use unresolved until an investigation establishes that the second route is independent with respect to miscoding. That route then supports the scoped claim while the original objection remains on record. Changing the investigation to cover attrition leaves the claim unresolved again. The Answer X-ray applies those decisions to the registered sentence and checks that its restriction to the study population appears in the wording.

The position reached in a review has its own record, a \texttt{Guardian\allowbreak Epistemic\allowbreak Disposition}. If that position changes, a \texttt{Guardian\allowbreak Belief\allowbreak Revision} links the earlier disposition to its successor. Together they preserve the history of a review, including the grounds available when an agent relied on the finding.

\subsection{How the architecture determines the review}
The proposed use determines which path through the graph the gate must inspect. Attribution requires the assertion and its source. Conditional use of a model result requires the rule application and its premise assessments. Independent corroboration requires at least two eligible evidential routes, a review of their dependence, and, across papers, a judgement that their findings admit the proposed comparison. A researcher can therefore preserve the attribution after revising an empirical conclusion about its content.

Let \(G\) be the graph available for review. For a proposition \(\phi\), intended use \(u\), scope \(\sigma\) and nominated record \(r\), the gate returns

\begin{equation}\label{eq:gate}D_G(u,\phi,\sigma,r)=(d,J,L),\end{equation}
where \(d\) is the decision, \(J\) identifies its grounds or a missing requirement and \(L\) contains the qualifications that apply to a permitted use. The gate recognises eleven uses. Attribution, observation, association, hypothesis, and prediction distinguish what an author says, what is observed, and what is conjectured or forecast. Model conclusion, empirical cause, independent corroboration, and transfer require more specific grounds. Agreement and contradiction are documentary judgements about the relation between findings. Table~\ref{tab:uses} summarises the records inspected for five of the eleven uses.

Consider two arguments for an effect of funding stress on lending. If a coding error affects the evidence for one argument, a reviewer can attach the objection to that source and warrant. A separately supported route can remain available after an independence review.

\begin{table}[htbp]\centering\small\setlength{\tabcolsep}{3pt}\caption{Proposed uses and the records examined.}\label{tab:uses}

\begin{tabular}{@{}>{\raggedright\arraybackslash}p{0.23\linewidth}>{\raggedright\arraybackslash}p{0.36\linewidth}>{\raggedright\arraybackslash}p{0.33\linewidth}@{}}\toprule
Use & Records inspected & What can be reported\\\midrule
Attribution & Assertion, proposition, matching source provenance & Source advances proposition\\
Model conclusion & Rule, application and premise dispositions & Conclusion under adopted premises\\
Empirical cause & Scoped disposition, warrants, evidence, challenges and diagnostics & Reviewed causal conclusion with limitations\\
Independent corroboration & Eligible routes, independence and comparability & Independent support under recorded conditions\\
Transfer & Source result, target, differences and bridge evidence & Finding under assessed bridge conditions\\
\bottomrule\end{tabular}\end{table}

A rebuttal aimed at the common conclusion has a wider reach. EFFO retains the target of the objection, its disposition, and the affected grounds, so the decision shows which route survived. Where a warrant calls for a diagnostic, the gate checks whether its detectable error is small enough to bear on the specified material error. These operations use the evidence and quantities supplied by the research review.

\subsection{From two meanings of demand to a documentary decision}
For a homogeneous good, let \(Q_t\) denote quantity purchased in period \(t\), \(P_t\) the unit price and \(V_t=P_tQ_t\) total expenditure. In Ricardo's hypothetical, \(Q_1/Q_0=0.9\) and \(V_1/V_0=2\). The implied price ratio is \(P_1/P_0=2/0.9=20/9\). The two observations are consistent with the same transactions. Identifying a shift in the demand schedule requires further evidence.

The executable example assigns the two readings to synthetic papers. Paper A's ``Table 1, volume column'' measures units sold. Paper B's ``Section 2, expenditure series'' measures money spent. Each assertion uses the term demand. An interpretation record ties the particular assertion to its context, candidate referent, and, where specified, operational measure. A comparison record then links the two interpretations to a candidate conclusion and a reasoned judgement of equivalent, conditionally comparable, different, or unclear meanings. The finding relation is recorded separately. Thus comparability answers one question, and agreement or conflict between comparable findings answers another. If compatibility depends on a unit conversion, its condition is retained for reporting.

For these passages the reviewed meanings differ for the proposed conclusion that the findings conflict. The gate retains both source attributions and withholds the joint claim. In the comparison case B reports an increase in physical purchases. The reviewer establishes comparable quantities and records a conflict between the findings. The difference in the authors' labels then presents no obstacle to reporting the documentary contradiction. Source identity, semantic compatibility, and finding relation each make a distinct contribution to the final decision.

\subsection{From the decision to the sentence}
The Answer X-ray checks the text against a versioned review graph and a catalogue of registered readings. A reading binds a clause to its proposition, proposed use, scope, record, and required qualifications. In the synthetic demand case, ``According to A, volume fell'' and ``According to B, spending rose'' each retain the force of the corresponding source assertion. The additional sentence ``For this market, comparing the two reports, the findings conflict'' proposes a new use. The audit identifies that sentence and returns the source-specific readings that remain supported.

An inference between sentences also carries a commitment. A reviewer can identify the link explicitly, and connectives such as ``therefore'' can nominate a preceding span as a premise. Cited premises must occur together in an eligible warrant or a reviewed rule for the conclusion. In a documentary comparison they must reference both reviewed source assertions. For example, two individually supported claims about bank lending can appear side by side. Joining them with ``therefore'' additionally requires grounds for deriving the second from the first. The audit can identify that missing step even if each sentence is warranted on separate grounds.

The audit handles registered clauses and reviewed paraphrases. It returns unregistered wording for interpretation and keeps its proposed reading separate from the evidence used for a decision. The audit locates findings with zero-based, half-open spans using the W3C Web Annotation Data Model \cite[sec. 4.2.5]{r27}. The reader can follow a disputed word, omitted qualification, or inferential link back to the relevant economic judgement.

\subsection{Question examination and custodial faithfulness}
The Question X-ray examines commitments introduced by the framing of an inquiry. Custodial faithfulness (\Amanah) examines whether a graph or answer preserves commitments from its reference. These assessments address question framing and representation fidelity separately from logical consistency.\footnote{The Question X-ray draws philosophical inspiration from the work of Mohammed Abed al-Jabri. The term \Amanah{} invokes entrustment in Taha Abderrahmane's account of trusteeship \cite{taha}. EFFO gives custodial faithfulness a technical definition for the representation and reporting of research.}

\paragraph{Question X-ray} Let a question be represented by
\[Q=(q,I,P,A,C,S,O).\]
Here \(q\) is the original wording, \(I\) the intended inquiry, \(P\) its presuppositions, \(A\) its adopted premises (including hypothetical stipulations), \(C\) its interpreted concepts, \(S\) its scope and \(O\) its objectives. A presupposition is a commitment introduced by the question's framing. An adopted assumption is a premise for the inquiry. A hypothetical stipulation fixes a premise for conditional reasoning. With a reviewed interpretation of \(Q\) and graph \(G\), the assessment returns
\begin{equation}\label{eq:question-assessment}
\mathcal{X}(Q,G)=(d_Q,J_Q,U_Q,b_Q,Q'),
\end{equation}
where \(d_Q\) is the disposition (well-posed, conditional, hold or unassessed), \(J_Q\) identifies the grounds, \(U_Q\) contains the individual findings, \(b_Q\) records answerability and \(Q'\) is an optional reformulation. A well-posed question can remain unresolved or underidentified. An underidentification finding requires grounds that establish the identification problem. The assessment preserves the original wording and records any proposed interpretation or reformulation separately for review.

The implementation uses \texttt{Question\allowbreak Record} and \texttt{Question\allowbreak Assessment}, reusing assessment targets, methods, evidence, evaluation contexts and proposition references. A reviewed catalogue distinguishes explicit from inferred commitments and nominates gate requests for presuppositions. The deterministic check evaluates these requests against the reviewed graph. Normative framing and alternative formulations remain advisory judgements.

\paragraph{Custodial faithfulness (\Amanah)} Faithfulness is assessed independently of authentication, truth and warrantedness. Let $R$ be a reference, $T$ its rendering and $c$ the intended use. An assessment returns
\begin{equation}\label{eq:fidelity}\mathcal{A}_f(R,T,c)=(d_f,J_f,\Delta),\end{equation}
where $d_f$ is the faithfulness disposition, $J_f$ identifies its grounds and $\Delta$ identifies material discrepancies. If $\mathcal M_c(R)$ denotes the material commitments of the reference for this use and $\mathcal C(T)$ the commitments conveyed by the rendering, a necessary preservation condition is
\[\mathcal{M}_c(R)\subseteq\mathcal{C}(T).\]
The semantic criterion guides the reviewed assessments used by the executable procedure. It makes the distinction between inherited weaknesses in a source and discrepancies introduced in its representation operational. An inherited weakness can remain visible in a faithful rendering and subsequently be challenged in an evidence review. Additional commitments attributed to the reference must also be warranted by it. New inferences may be introduced if their origin and grounds are separately identified. A faithful rendering of a contested claim need not establish its truth.

The ontology introduces \texttt{Faithfulness\allowbreak Assessment} and the general reference and failure-mode relations \texttt{assessment\allowbreak Reference} and \texttt{assessment\allowbreak FailureMode}. Encoding reviews compare a source and its graph representation; reporting reviews compare reviewed commitments and wording. Addition, omission and distortion are discrepancy categories. Existing assessment predicates identify the target, context, method, evidence and conclusion. A positive fidelity finding requires an applicable, affirmative review. The gate can permit qualified attribution with fidelity recorded as unassessed, subject to its other requirements. The gate evaluates encoding reviews for attribution and explicitly reported evidence-to-source dependencies in the applicable context. The Answer X-ray records reporting fidelity separately from its release decision.

\paragraph{A matched inquiry} Consider the question ``What explains the increase in systemic risk associated with greater interconnectedness?'' Its framing presupposes an increase. A reviewed assessment may instead retain the inquiry as conditional, or propose asking under which network structures interconnectedness amplifies or mitigates risk. If the question explicitly stipulates an increase for a counterfactual exercise, the stipulation is not an empirical claim. In the payroll case below, the distinction between recorded job titles and equivalent duties likewise affects the question before it affects the answer. Section~\ref{sec:evaluation} evaluates these distinctions using matched reviewed records.
\section{Evaluation and results}\label{sec:evaluation}
\subsection{Materials and protocol}
The evaluation asks whether EFFO represents the distinctions in the competency questions, applies its stated policies to reviewed records and changes only the decisions affected by selected perturbations. It combines three forms of evidence. Formal checks address ontology conformance, consistency and graph constraints. Implementation tests and matched graph contrasts address behaviour under prescribed inputs, including the preservation of separately supported uses. Published-source cases illustrate how those assessments attach to actual passages. The coded passages and reviewed records are supplied to the system, so the unit of assessment is a specified query, use request or passage over a graph.
We counted distinct triples, named OWL declarations and class relations in EFFO 1.1.0 and traced the imports of the modular ontology. All 136 tests of the released implementation passed, including the SHACL checks. The suite expanded to 144 tests with the addition of cross-paper meaning checks, and all passed. Both evaluations confirmed that the complete ontology conforms to OWL 2 DL and is consistent under HermiT. We repeated the 29 tests most directly relevant to the paper, comprising 15 on evidence review, five on the interpretation of source meanings and nine on answer auditing. All 29 passed.

Matched graphs isolate the record on which each decision depends. Let \(\proj_K(G)\) retain only the information fields in \(K\) from graph \(G\). If \(\proj_K(G_1)\cong\proj_K(G_2)\), a deterministic rule that uses only the projection and is invariant to blank-node renaming returns the same decision for both graphs given the same request. Distinct expected decisions therefore require information beyond that projection. The contrasts apply this test to model scope, evidential independence and reviewed question commitments. The result identifies information lost in a specified projection. Any alternative representation that preserves the decisive information could, in principle, make the same distinction.

The extension evaluation passed all 223 tests, including SHACL tests. Separate checks verified ontology coherence, graph isomorphism of the standalone export, OWL~2~DL profile conformance and consistency under HermiT. The focused extension evaluation comprises 31 cases within this suite. Each case specifies an expected decision against reviewed records; matched perturbations isolate the relevant assessment input. Table~\ref{tab:extension-results} reports the observed results.

\subsection{Retrieval and model application}
CQ1. The query for direct subclasses of \texttt{Model\allowbreak Parameter\allowbreak Specification} returned the Solow, Ramsey, and strategic bank parameter classes identified in Section~\ref{sec:cross-domain}. The common category supports retrieval across macroeconomics and financial networks, and each result retains its specialist class. This is a query over the released schema. An equivalent instance-level query would select parameter records typed with one of these classes or its descendants.

CQ2. For Shephard's lemma we varied the assessment of differentiability while holding fixed the intended use of the cost gradient. Adoption in the smooth case licensed a conditional model result. Rejection at the price tie blocked the application. Removing the disposition at the tie made the application unresolved. All three graphs retained the proposition about using the gradient to recover factor demand. A projection that kept only that proposition would collapse three economically distinct states. The model-application record preserved all three.

\subsection{Specialist records, equation changes, and challenges}
Three checks trace what changes when a graph is revised at different levels. In the reserving case (Section~\ref{sec:reserving}), a query restricted to the same observation, valuation basis, and currency retrieved ultimate and unpaid claims separately for each model. The unpaid amounts were \pounds{}150,000 and \pounds{}240,000. Both pointed to the same observed \pounds{}600,000. The observation and the change in the model assumption can thus be traced separately.

In the cost example (Section~\ref{sec:model-lineage}), we followed the registered before- and after-edit roles to the two expression trees, read the operators and ordered operands, and evaluated each right-hand side at the same input values. At \(F=4\), the fixed-cost term accounted for the four-unit difference. A separate equivalence record identified zero fixed cost as the condition for equal predictions.

In the subsidy example (Section~\ref{sec:guardian}), the population-qualified causal sentence was held when the objection was open and the alternative warrant lacked a relevant independence review. It was released when that review covered miscoding and held again when the review covered attrition. The identifier of the original objection remained in all three decision traces. With the miscoding review in place, removing the population qualification also held the sentence. The last change affected the wording alone.

\subsection{Systemic risk across two channels}
The clearing and shared-asset cases in Section~\ref{sec:risk-mechanisms} put the model-scope and evidential-use questions to a common test. Table~\ref{tab:systemic} gives the numerical contrasts. For the payment chain we recorded B's outside cash, computed receipts, liabilities, and candidate payment in each scenario and checked the resulting vector against equation~\eqref{eq:clearing-payments}. The two stressed scenarios have the same shock at A. Changing only B's outside cash changes the shortfall reaching C. For the asset case we held fixed the sale, the observed price change, and B's position. The two parameter pairs reproduce the same observed loss but imply different values for B's holdings had A sold nothing.

\begin{table}[htbp]\centering\small\setlength{\tabcolsep}{3pt}\caption{Numerical contrasts in the systemic-risk cases.}\label{tab:systemic}

\begin{tabular}{@{}>{\raggedright\arraybackslash}p{0.26\linewidth}>{\raggedright\arraybackslash}p{0.16\linewidth}>{\raggedright\arraybackslash}p{0.16\linewidth}>{\raggedright\arraybackslash}p{0.16\linewidth}>{\raggedright\arraybackslash}p{0.16\linewidth}@{}}\toprule
\multicolumn{5}{l}{Panel A: Payment chain}\\Scenario & \((a,b)\) & A pays B & B pays C & C's shortfall\\\midrule
Baseline & (80,10) & 80 & 80 & 0\\
A shocked & (60,10) & 60 & 70 & 10\\
B buffered & (60,20) & 60 & 80 & 0\\
\midrule\multicolumn{5}{l}{Panel B: A sells four units; B retains 20}\\Scenario & $(\delta,\lambda)$ & Price & B's loss & Sale effect on B's loss\\\midrule Common repricing & (5,0)&95&100&0\\Repricing + impact &(3,0.5)&95&100&40\\\bottomrule\end{tabular}\end{table}

A separate gate check nominated the proposition that A's sale affected B as a scoped hypothesis. That record licensed reporting the hypothesis. Submitting the same record as grounds for empirical causation returned unresolved. The calculation and the gate decision answer complementary questions: the impact specification determines the size of the spillover in the scenario, while the evidence review determines whether the mechanism may be reported as an empirical finding.

\subsection{Corroboration and transfer}
CQ3. We constructed eight versions of a two-paper evidence review. Each version contained the same two sources and the same warrant--evidence--source links. The design crossed three binary conditions: whether the disposition linked a passage-grounded meaning review, whether the evidence had a positive independence assessment, and whether the studies identified the same dataset. Table~\ref{tab:corroboration} reports all eight decisions.

Only one of the eight configurations licensed independent corroboration. Distinct dataset identifiers alone left independence open. A shared dataset left corroboration unresolved even when the investigation recorded a positive independence judgement.

\begin{table}[htbp]\centering\small\setlength{\tabcolsep}{3pt}\caption{Independent corroboration across eight evidence graphs.}\label{tab:corroboration}

\begin{tabular}{@{}>{\raggedright\arraybackslash}p{0.22\linewidth}>{\raggedright\arraybackslash}p{0.24\linewidth}>{\raggedright\arraybackslash}p{0.23\linewidth}>{\raggedright\arraybackslash}p{0.23\linewidth}@{}}\toprule
Meaning review & Independence review & Distinct data & Shared data\\\midrule
No & No & Unresolved & Unresolved\\
No & Yes & Unresolved & Unresolved\\
Yes & No & Unresolved & Unresolved\\
Yes & Yes & Licensed & Unresolved\\
\bottomrule\end{tabular}\end{table}

Counting papers gives the same answer in all eight configurations. The gate distinguishes them by the meanings compared and the dependence between the two evidential routes. The policy used in this contrast requires comparable meanings, distinct data and an applicable review that supports independence. Reanalysis of shared data can still support other uses, such as checking reproducibility or examining a different identification strategy.

Transfer showed a different dependence on context. Moving the assessment of a bridge premise from the target setting to the source setting preserved the source result and left the transfer unresolved. In the causal-review tests, a minimum detectable error of 20 exceeded the material error threshold of 10 on the same scale. Lowering the minimum detectable error to 8 satisfied the sensitivity requirement, subject to the recorded outcome and caveats. Recording a statistically insignificant result alone left the question unresolved. In each case the decisive information concerns the particular grounds required for the proposed use.

\paragraph{A shared assumption across distinct payrolls} Two constructed studies report that, within a recorded job title, women's mean annual salary was 10\% lower than men's. Table~\ref{tab:payroll} separates reporting that estimate from three further uses. The within-title comparison has direct support in both payrolls. Substituting ``for the same work'' changes the groups being compared. The within-title record alone leaves that comparison unresolved.

\begin{table}[htbp]\centering\small\setlength{\tabcolsep}{3pt}\caption{Synthetic payroll studies: effect of disclosing a shared identifying assumption.}\label{tab:payroll}

\begin{tabular}{@{}>{\raggedright\arraybackslash}p{0.49\linewidth}>{\raggedright\arraybackslash}p{0.22\linewidth}>{\raggedright\arraybackslash}p{0.21\linewidth}@{}}\toprule
Proposed use & Before disclosure & After disclosure\\\midrule
Report within-title estimates & Licensed & Licensed\\
Within-title association & Licensed & Licensed\\
Equivalent-duties association from title alone & Unresolved & Unresolved\\
Independent corroboration of pay-rule effect & Licensed & Unresolved\\
\bottomrule\end{tabular}\end{table}

The causal claim asks what the same women would have earned for equivalent duties under the men's pay schedule. For this test we stipulated two arguments identifying that effect and a favourable review of their independence. Recording one further link disclosed that both arguments identified equivalent duties by job title. The gate then named the shared identifying assumption as the grounds for withholding corroboration. In the two-sentence synthesis the Answer X-ray retained the within-title estimate and held the sentence claiming that the studies ``independently confirm'' a 10\% pay-rule effect. A separate audit held the purely descriptive ``for the same work'' sentence when its only ground was the within-title record.

\subsection{Source meaning and the wording of a conclusion}
CQ4. In the demand comparison, the gate returned the volume column in paper A and the expenditure passage in paper B as the grounds for withholding a documentary contradiction. Both attributions passed. When the two descriptions referred to comparable purchases and the reviewer recorded conflicting findings, the documentary contradiction passed even though the papers used different words. A control held the passages and measures fixed and replaced the meaning assessment with a record asserting equivalence and conflict. The gate licensed the documentary contradiction on those inputs. Its trace identifies the equivalence judgement and the passages a reviewer would examine to correct it. This is a boundary case for the method. A mistaken meaning review can produce a mistaken decision even when the implementation applies its policy correctly. The trace locates the judgement that would need to be revised.

CQ5. The answer audit marked both demand attributions as supported and held the headline that characterised them as contradictory. In the paired case with a warranted contradiction, both source links were required. Removing one held the headline. In another test, equivalence depended on a conversion between cases and bottles. Once the condition was recorded, omitting it from the sentence held the wording. Restoring the condition licensed it. A transfer test yielded the same pattern when a required bridge premise was dropped from the answer. These results distinguish support for a claim in the graph from support for the particular sentence that reports it.

\subsection{A published comparison of aggregate markups}
\begin{figure}[htbp]\centering\includegraphics[width=\linewidth]{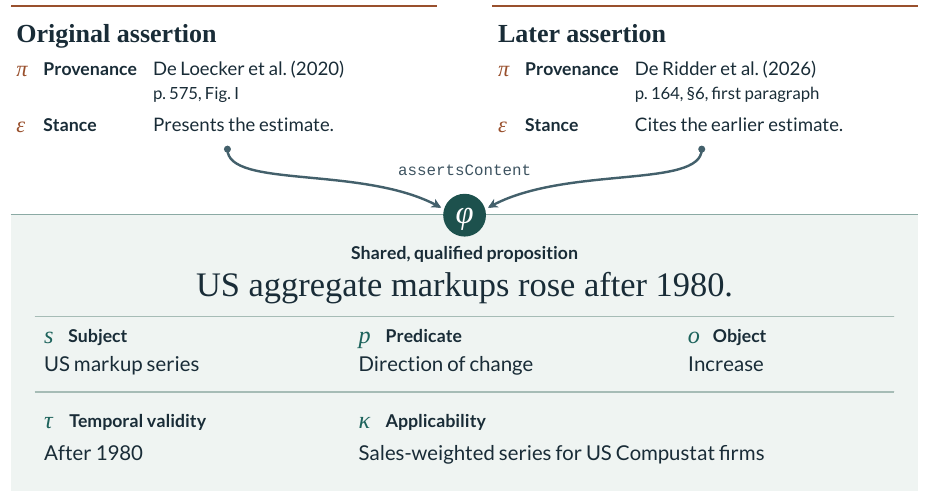}\caption{One finding about US markups, two source assertions. The later study cites the original US estimate; the population, weighting and period delimit the shared proposition.}\label{fig:markups}\end{figure}

De Ridder, Grassi, and Morzenti discuss De Loecker, Eeckhout, and Unger's estimate of the rise in US markups before presenting their own evidence from France \cite{r28,r29}. Figure~\ref{fig:markups} traces the two US passages to the same estimate. Both authorship teams can be cited for reporting the direction of the US trend. The second passage attributes the result to the first study, so it supplies no independent estimate of that trend.

We coded ten assertions in seven passages from the journal versions. Each record identifies the quoted passage, and each comparison identifies its population, period, measure, and dataset. The US series uses Compustat. The French analysis links firm accounts to product-level manufacturing data. The US figure is a sales-weighted arithmetic mean for 2016. The French figures average annual sales-weighted harmonic means for 2010--2019. The French study plots each trend as an index with a 2010 base of one \cite[p. 165, Fig. 5 and accompanying text]{r28}. Table~\ref{tab:markup-decisions} reports the resulting decisions.

\begin{table}[htbp]\centering\small\setlength{\tabcolsep}{3pt}\caption{Two published markup studies: reviewed uses.}\label{tab:markup-decisions}

\begin{tabular}{@{}>{\raggedright\arraybackslash}p{0.28\linewidth}>{\raggedright\arraybackslash}p{0.33\linewidth}>{\raggedright\arraybackslash}p{0.31\linewidth}@{}}\toprule
Passage & Proposed use & Outcome\\\midrule
De Loecker et al., p. 575, Fig. I, eq. (8) & US markup rise 1.21 (1980) to 1.61 (2016) & Attribution allowed\\
De Ridder et al., p. 164, sec. 6 & Agreement or independent corroboration & Agreement allowed; corroboration unresolved\\
De Ridder et al., p. 165, Fig. 5 and text & French averages 1.08 (revenue) and 1.45 (quantity), with a 2010 base for the trend indices & Attributions supported; contradiction unresolved\\
\bottomrule\end{tabular}\end{table}

In a four-sentence synthesis the X-ray supported the first three sentences and held the fourth: ``Taken together, these figures give conflicting estimates of the same level.'' Removing that sentence released the paragraph. The combined ontology and case passed the OWL 2 DL profile check. HermiT found it consistent, with no unsatisfiable named classes. The graph conformed to the SHACL shapes. In separate controls, removing a passage locator or a dataset link produced a violation at the affected record.

\subsection{Payment timing in interbank and supplier networks}
\begin{figure}[htbp]\centering\includegraphics[width=\linewidth]{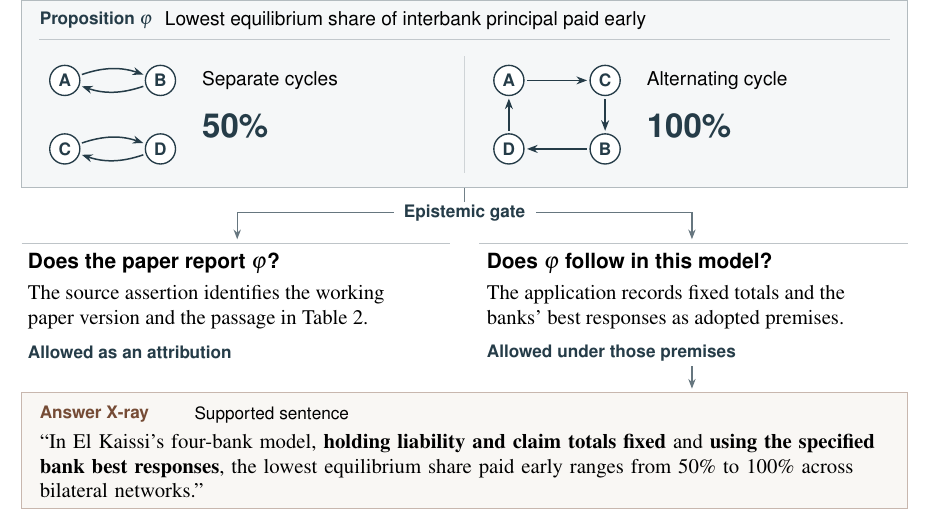}\caption{Two uses of the same repayment result. Each arrow represents one unit owed by debtor to creditor. A and B are liquidity-sensitive dealers; C and D are cash-rich banks \cite[sec. VI.A, Table 2]{r30}.}\label{fig:repayment}\end{figure}

In El Kaissi's graphon working paper, a bank can retain liquidity by deferring an affordable payment. With bank-level liabilities and claims fixed, the four-bank example yields minimum equilibrium early repayments of 50\% of principal in two separate cycles and 100\% in an alternating cycle. Mechanical clearing gives full early repayment in both networks \cite[p. 15, Table 2]{r30}. Figure~\ref{fig:repayment} denotes the repayment proposition by \(\phi\) and traces its use to the attribution and model-application records.

Hardy, Saffie, and Simonovska study trade credit. For a non-exporter with net foreign-currency exposure of 17\% of assets, a 10\% depreciation is associated with receivables lower by 0.14 percentage points of assets and cash higher by 0.17 points, relative to an unexposed firm. The authors interpret this as consistent with suppliers asking buyers to pay more up front \cite[pp. 12--13, Table 8]{r31}.

The gate permits ten attributions, the model result under its stated premises, the estimates as an association and the advance-payment account as the authors' hypothesis. The Answer X-ray supports the three sentences expressing those uses and holds a fourth: ``Applied to banks, the dollar-risk estimates confirm strategic deferral of interbank payments that the debtor could afford.'' Earlier receipts for a creditor and later payments by a debtor can both preserve cash. Establishing bank deferral requires evidence of an obligation due, ability to pay and the choice to delay. A warrant citing the supplier data leaves that premise unresolved. Removing the fourth sentence releases the synthesis. The graph passed SHACL validation and, with EFFO, the OWL 2 DL and HermiT checks. Reversing the supplier's role or the bank's payment direction triggered a SHACL violation.

\FloatBarrier
\subsection{Custodial faithfulness and question examination}
\label{sec:extension-evaluation}
The encoding contrasts vary the reviewed verdict and discrepancy category while retaining the target, reference and context. Faithful encodings receive a positive assessment; additions, omissions and distortions receive an unfaithful assessment. A different reference leaves the encoding unassessed. Reporting contrasts distinguish omitted qualifications from absent review coverage and unmatched wording. The eight cases distinguish review status and fidelity defects while holding the represented economic content fixed.

Six question-policy contrasts supply gate decisions to isolate the treatment of reviewed commitments. Supported presuppositions permit inquiry; unresolved or rejected grounds and attribution alone lead to a hold. Assumptions and hypothetical stipulations receive a conditional disposition. The original wording persists across these decisions.

\begin{table}[htbp]\centering\small
\caption{The 31 focused cases within the 223-test extension evaluation.}\label{tab:extension-results}
\begin{tabular}{p{0.68\linewidth}rr}\toprule
Evaluation family & Cases & Passed\\\midrule
Encoding and reporting fidelity & 8 & 8\\
Question policy & 6 & 6\\
Connected payroll assessments & 4 & 4\\
Projection contrasts & 2 & 2\\
Evidence fidelity & 3 & 3\\
Published markup case & 4 & 4\\
Published liquidity-transmission case & 4 & 4\\\midrule
Total & 31 & 31\\\bottomrule
\end{tabular}\end{table}

\subsection{Connected assessments and projection contrasts}
\begin{figure}[htbp]
\centering
\includegraphics[width=0.92\linewidth]{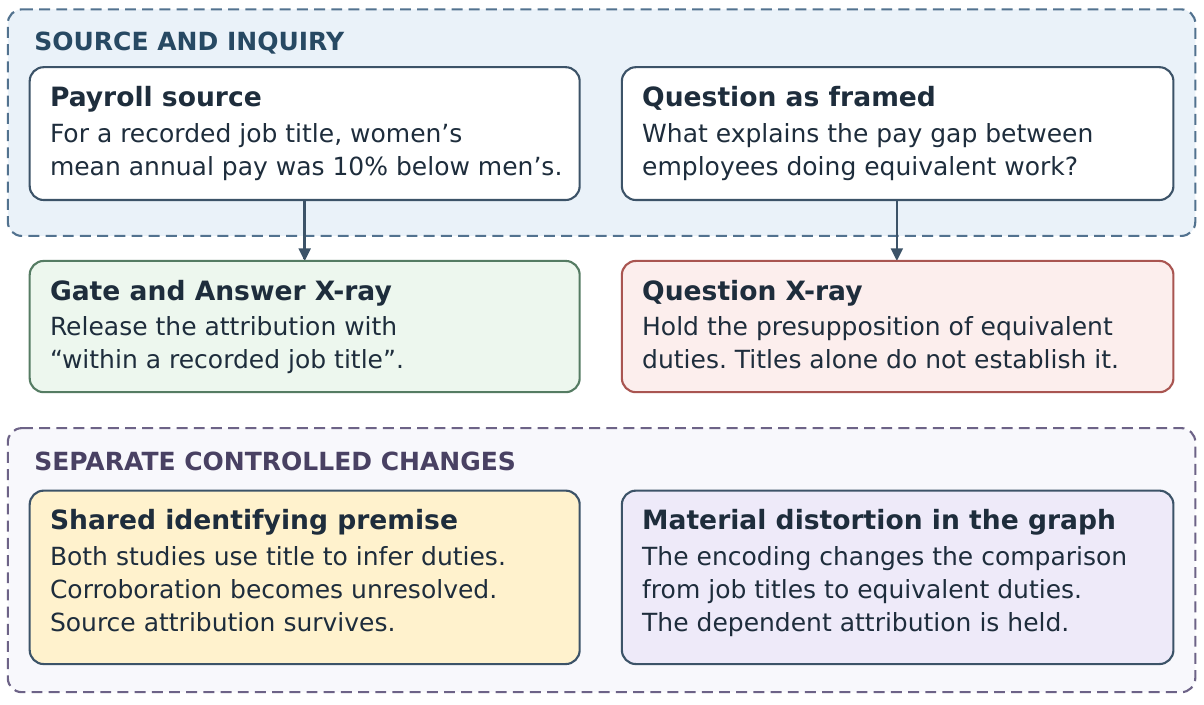}
\caption{Decision trace for the synthetic payroll example. The disclosed shared proxy concerns independent corroboration. The distorted encoding concerns the fidelity of a representation to its source. The two changes are tested separately.}
\label{fig:payroll}
\end{figure}

Four payroll configurations call the Question X-ray, epistemic gate and Answer X-ray on a common reviewed graph. The question presupposes equivalent work, whereas the assertion concerns recorded job titles. The question is held in each configuration. A qualified attribution is released with faithful or unassessed encoding; a material encoding defect or omitted scope holds the answer. The question and answer dispositions identify separate assessment objects. Removing the encoding review removes its restriction on attribution.
Figure~\ref{fig:payroll} traces the qualified attribution and the unresolved stronger claim in the synthetic example. The encoding-defect variant illustrates a separate reason to hold a dependent attribution.

A further matched contrast holds the graph and wording fixed while varying the reviewed role of a proposition. A rejected model premise leads to a held presupposition, whereas hypothetical stipulation permits conditional inquiry. In the model projection experiment, adopted and rejected premises yield conditional permission and blocked application respectively. Deleting the premise dispositions makes the two graphs isomorphic and both applications unresolved. The distinction therefore depends on information removed by the projection.

Three evidence contrasts vary a scoped encoding review of an observation's evidence item. Faithful encoding permits the observation; a distortion in the applicable context leaves it unresolved; a distortion reviewed in another context preserves permission. Deleting the review restores permission to report the observation without establishing encoding fidelity.

\subsection{Faithfulness and inquiry in published literature}
The markup graph supplies the original source-linked assertion of the American markup of 1.61 in 2016. Controlled encoding reviews change the release decision from release to hold while the reporting assessment remains faithful to the registered wording. Removing the review restores attribution. The question about conflicting estimates of the same markup level is held when conflict is a presupposition: the documentary comparison identifies different estimands. The hypothetical version receives a conditional disposition.

In the liquidity-transmission graph, a controlled distortion review of supplier evidence changes the association decision from permission to unresolved. The independent four-bank model application retains conditional permission, and empirical transfer to interbank deferral remains unresolved. The question presupposing empirical confirmation of strategic deferral is held by the transfer assessment; treating the relationship as hypothetical permits conditional inquiry. These contrasts use the existing passage-linked graphs and vary the review annotations rather than the published estimates.

\subsection{Revision, conflicting assessments and cross-domain policy reuse}\label{sec:ci-controlled}
An earlier repository validation run recorded 232 successful test executions using the published EFFO~1.2.0 policies. The additions comprise four distinct cases and five re-executions of the existing meaning-review tests. Standalone OWL profile and HermiT validation also passed. This evaluation extends the earlier 31-case extension evaluation with correction, role discrimination and premise conflict contrasts.

The demand experiment first evaluates the original comparison, then replaces its reviewed outcome and finding relation with equivalence and contradiction. Finally it restores both fields and checks exact equality with the original triple set. The two source attributions remain licensed at every stage. The documentary decision changes from unresolved to licensed and back to unresolved. This demonstrates recovery under explicit correction rather than automatic detection of an erroneous interpretation.

Three synthetic scenarios concern driving restrictions and pollution, insurance coverage and emergency department visits, and tariffs and consumer prices. Each uses the same general record types and policy sequence, with a fixed proposition identifier within the scenario. A sourced assertion permits attribution; a nominated hypothesis permits hypothetical reporting but not observation or empirical causation. Changing the role to observation leaves the use unresolved until sourced evidence is supplied. A separate model application licenses conditional use with an adopted premise. Adding a second assessment rejecting that premise blocks the application while the observation remains licensed; removing the conflicting assessment restores conditional permission. Table~\ref{tab:revision} summarises the executed contrasts.

\begin{table}[htbp]
\centering
\caption{Additional controlled cases in the repository validation suite.}\label{tab:revision}
\small
\begin{tabularx}{\linewidth}{@{}p{.25\linewidth}Xr@{}}
\toprule
Case & Observed behaviour & Passed \\
\midrule
Demand correction & Unresolved, licensed, unresolved; both attributions retained & 1/1 \\
Environmental economics & Role discrimination, premise conflict and restoration & 1/1 \\
Health economics & Same policy sequence & 1/1 \\
International trade & Same policy sequence & 1/1 \\
\bottomrule
\end{tabularx}
\end{table}

These synthetic cases apply the same policies to matched graphs across economic settings. The conflict test isolates how a recorded premise rejection changes a model decision while independent observational support persists.

\subsection{Symbolic portability on three published-study cases}\label{sec:portability}

Three source-grounded replays test the portability of EFFO~1.2.0 across environmental economics, health economics and international trade. We encoded passages from four published studies and recorded the interpretations, proposed uses and expected decisions before execution. The experiment applies the fixed vocabulary and policies to distinct, passage-linked assessment problems.

The three published-study cases and the companion demand-correction case passed on the pinned validation stack (RDFLib~7.5.0 and pytest~8.3.5), bringing the repository validation total to 236 successful test executions. The run verified the checksums of 729 frozen EFFO files and the locked replay inputs. The native decisions, supporting records and Answer X-ray traces matched the archived Serd~0.32.4 replay in all four cases. Table~\ref{tab:portability} reports the native decisions for the three published-study cases.

\begin{table}[htbp]
\centering\small\setlength{\tabcolsep}{4pt}
\caption{Decisions from the three native source-grounded replays.}
\label{tab:portability}
\begin{tabular}{@{}>{\raggedright\arraybackslash}p{0.23\linewidth}>{\raggedright\arraybackslash}p{0.33\linewidth}>{\raggedright\arraybackslash}p{0.36\linewidth}@{}}
\toprule
Case & Licensed use & Unresolved use and decisive record\\
\midrule
Mexico City driving restrictions \cite{case-davis} &
Report the air-quality and fleet findings. Use the air-quality result as a scoped association. &
Transfer to a hypothetical city. The identified bridge between settings lacked sourced support in the target city.\\
\addlinespace
Oregon Medicaid lottery \cite{case-baicker} &
Attribute the systolic blood pressure and depression screening estimates. &
Infer an exactly zero effect on systolic blood pressure. An open objection cited the interval that undercut this use.\\
\addlinespace
US tariffs \cite{case-amiti,case-fajgelbaum} &
Attribute both estimates of real income loss. &
Claim a direct contradiction. The meaning review distinguished the end-of-year monthly flow from a short-run aggregate.\\
\bottomrule
\end{tabular}
\end{table}

In the Oregon case, the reported systolic effect was \(-0.52\) mm~Hg, with a 95\% confidence interval from \(-2.97\) to \(1.93\) mm~Hg \cite[Table~2]{case-baicker}. In a controlled variant, removing the imprecision objection let the deliberately favourable review license the exact-zero claim. Both source attributions remained supported. The change exposes dependence on the supplied objection. In the tariff case, the Answer X-ray held the sentence claiming a contradiction and supported the two source-qualified sentences.

The replay harness also repeats the demand correction with sentence-level auditing. The gate moved from unresolved to licensed and back to unresolved. The Answer X-ray moved from hold to release and back to hold. The earlier snapshot retained the erroneous review and the active graph received a corrected one. Both attributions remained supported, and all 30 triples outside the comparison review were identical throughout.

\section{Discussion}
\subsection{Implications for scholarly information processing}
EFFO connects retrieval to assessment. Retrieving the two demand reports brings evidence about units purchased and expenditure into the same review. A comparison record specifies which quantity each source measures and which conclusion the comparison can support. The same mechanism applies when a literature review encounters different estimands or a proposed transfer between settings.

The production and clearing cases connect scope to the kind of conclusion under review. Differentiability determines whether a cost gradient exists at a particular price. A clearing calculation identifies a candidate payment under a model. Evidence of settlement establishes whether the payment occurred. The ontology preserves these distinctions so a system can trace each conclusion to the premise or observation it requires.

The systemic-risk cases show why the operative mechanism belongs in the record. An intermediary's liquidity buffer governs how far a payment shortfall travels. Price impact governs how much of a loss is transmitted through an asset sale. EFFO keeps the exposure, mechanism and outcome available for separate inspection, so a reviewer can locate the input that changes a counterfactual result.

In a synthesis, shared administrative data can support reproducibility, error checking or a new identification strategy. Independent corroboration requires separately supported evidential routes and a positive independence review. This distinction follows the National Academies' definitions of reproducibility and replicability \cite{r32}. By recording the use under review, EFFO preserves the contribution of a reanalysis and makes its claim to independence assessable.

\subsection{Revising a synthesis when the evidence changes}
Consider one hundred hypothetical payroll studies. Each reports that, within a given job title, women's mean annual salary was 10\% lower than men's. Separate payrolls extend the range of employers for which the association is documented. Whether the gap persists among people doing equivalent work is a different question. All one hundred studies could rely on the same premise to answer it: employees with that title perform the same duties.

A single payroll shows exactly what remains open. Four women and four men hold one title. Three women and two men earn \pounds{}40,000 each. The others earn \pounds{}60,000 each. The group means are \pounds{}45,000 and \pounds{}50,000. If all eight perform the same duties, the within-duty gap is 10\%. The same payroll is compatible with two distinct sets of duties, one paid at \pounds{}40,000 and the other at \pounds{}60,000. In that case women and men receive equal pay within each duty group. The salaries and titles alone therefore do not identify a within-duty gap. The distinction concerns which comparison the data identify. Explaining why pay or task assignments differ requires further evidence.

Table~\ref{tab:payroll} shows how one shared premise changes a synthesis. An audit of actual task assignments could test whether the title captures the relevant duties at each employer. A subsequent review could cite that audit, record its coverage and revise the decision for the employees it covers. The association among employees doing equivalent work could then be assessed directly. Estimating the effect of a pay rule would still require a credible counterfactual. A reader could follow the disputed words ``for the same work'' back to the premise they require and to the evidence that now bears on it.

\subsection{Limitations}
The experiments test specified uses on reviewed records. The published-source cases use one coding of each passage, and the portability pilot's readings and expected decisions were prepared within the same evaluation. The gate applies fidelity reviews to attribution and explicit evidence-to-source dependencies. Independent annotation, automated extraction and comparisons across architectures are separate evaluation tasks.

\section{Conclusion}
EFFO makes the grounds for reusing a research claim explicit and executable. It combines a domain ontology with checks on the commitments of a question, the fidelity of a representation, the warrant for a proposed use and the wording of the resulting answer. The assessment can distinguish what was asserted, assumed, observed or inferred while keeping the source and context available for scrutiny.

The evaluation demonstrates why those distinctions matter. A correction restores the documentary decision and preserves both demand attributions. Disclosing a shared premise restricts a corroboration claim while retaining source-qualified results. The synthetic contrasts isolate the effect of changes to epistemic role and premise assessments. The passage-linked replays exercise the same policies on contextual transfer, an exact-zero claim and comparisons between estimands.

For scholarly search, evidence synthesis and AI-assisted research, this architecture provides a basis for tracing a sentence to its sources, reviewed grounds and required qualifications. When those grounds change, a synthesis can revise the affected conclusions and retain independently supported ones. That ability makes critical scrutiny and revision part of the information system itself.

\section*{Declaration of competing interests}
The author declares no competing interests.

\section*{Funding}
This research received no external funding.

\section*{Ethics approval}
The study involved no human participants or patients. Ethics approval was not required.

\section*{Data and software availability}
The Economic \& Financial Foundational Ontology (EFFO) is publicly available under the MIT licence at \url{https://github.com/hichamelkaissi/effo}.

The evaluation uses EFFO~1.2.0. The repository provides the modular ontology, consolidated Turtle distribution, executable assessment policies, validation suites and supporting documentation.

The accompanying replication materials provide the source-linked RDF graphs, passage locators, experimental configurations, expected decisions, observed results and instructions for reproducing the reported evaluations. The archived validation records document the Python, SHACL, OWL~2~DL and HermiT results. The replication materials specify the exact software snapshots and execution configurations.

\Needspace{8\baselineskip}


\begin{thebibliography}{99}
\raggedright
\bibitem{r1} D. Ricardo. Letter XVIII, Ricardo to Malthus, 30 August 1814. In J. Bonar, editor, Letters of David Ricardo to Thomas Robert Malthus, 1810--1823, pages 40--42. Clarendon Press, Oxford, 1887. \href{https://www.gutenberg.org/cache/epub/36345/pg36345-images.html#Page_42}{Project Gutenberg, p.~42}.
\bibitem{tversky-kahneman} A. Tversky and D. Kahneman. Judgment under uncertainty: Heuristics and biases. Science, 185(4157):1124--1131, 1974. \href{https://doi.org/10.1126/science.185.4157.1124}{\nolinkurl{doi:10.1126/science.185.4157.1124}}.
\bibitem{caliskan} A. Caliskan, J. J. Bryson, and A. Narayanan. Semantics derived automatically from language corpora contain human-like biases. Science, 356(6334):183--186, 2017. \href{https://doi.org/10.1126/science.aal4230}{\nolinkurl{doi:10.1126/science.aal4230}}.
\bibitem{r2} G. Amaral, T. P. Sales, and G. Guizzardi. Towards an ontology network in finance and economics. In Advances in Enterprise Engineering XV, volume 441 of Lecture Notes in Business Information Processing, pages 42--57. Springer, 2022. \href{https://doi.org/10.1007/978-3-031-11520-2_4}{\nolinkurl{doi:10.1007/978-3-031-11520-2_4}}.
\bibitem{r3} M. Bennett. The Financial Industry Business Ontology: Best practice for big data. Journal of Banking Regulation, 14:255--268, 2013. \href{https://doi.org/10.1057/jbr.2013.13}{\nolinkurl{doi:10.1057/jbr.2013.13}}.
\bibitem{r4} EDM Council. Financial Industry Business Ontology, n.d. URL \url{https://spec.edmcouncil.org/fibo/}.
\bibitem{r5} I. Blums and H. Weigand. Consolidating economic exchange ontologies for financial reporting standard setting. Data \& Knowledge Engineering, 145:102148, 2023. \href{https://doi.org/10.1016/j.datak.2023.102148}{\nolinkurl{doi:10.1016/j.datak.2023.102148}}.
\bibitem{r6} P. Garg and T. Fetzer. Causal claims in economics. Working Paper 11462, CESifo, 2024. URL \url{https://www.ifo.de/en/cesifo/publications/2024/working-paper/causal-claims-economics}.
\bibitem{r7} T. Clark, P. N. Ciccarese, and C. A. Goble. Micropublications: A semantic model for claims, evidence, arguments and annotations in biomedical communications. Journal of Biomedical Semantics, 5:28, 2014. \href{https://doi.org/10.1186/2041-1480-5-28}{\nolinkurl{doi:10.1186/2041-1480-5-28}}.
\bibitem{r8} M. H. Brush, K. Shefchek, and M. Haendel. SEPIO: A semantic model for the integration and analysis of scientific evidence. In Proceedings of the Joint International Conference on Biological Ontology and BioCreative, volume 1747 of CEUR Workshop Proceedings, 2016. URL \url{https://ceur-ws.org/Vol-1747/IT605_ICBO2016.pdf}.
\bibitem{r9} T. Lebo, S. Sahoo, and D. McGuinness, editors. PROV-O: The PROV Ontology. World Wide Web Consortium, 2013. URL \url{https://www.w3.org/TR/2013/REC-prov-o-20130430/}. W3C Recommendation.
\bibitem{r10} J. Nagel. Testimony. In Knowledge: A Very Short Introduction, chapter 6, pages 72--86. Oxford University Press, 2014. \href{https://doi.org/10.1093/actrade/9780199661268.003.0006}{\nolinkurl{doi:10.1093/actrade/9780199661268.003.0006}}.
\bibitem{r11} T. F. Gordon, H. Prakken, and D. Walton. The Carneades model of argument and burden of proof. Artificial Intelligence, 171:875--896, 2007. \href{https://doi.org/10.1016/j.artint.2007.04.010}{\nolinkurl{doi:10.1016/j.artint.2007.04.010}}.
\bibitem{r12} L. Serafini and M. Homola. Contextualized knowledge repositories for the Semantic Web. Journal of Web Semantics, 12--13:64--87, 2012. \href{https://doi.org/10.1016/j.websem.2011.12.003}{\nolinkurl{doi:10.1016/j.websem.2011.12.003}}.
\bibitem{r13} A. Oelen, M. Y. Jaradeh, K. E. Farfar, M. Stocker, and S. Auer. Comparing research contributions in a scholarly knowledge graph. In Proceedings of the Third International Workshop on Capturing Scientific Knowledge (SciKnow 2019), volume 2526 of CEUR Workshop Proceedings, pages 21--26, 2019. URL \url{https://ceur-ws.org/Vol-2526/paper3.pdf}.
\bibitem{r14} R. Adcock and D. Collier. Measurement validity: A shared standard for qualitative and quantitative research. American Political Science Review, 95(3):529--546, 2001. \href{https://doi.org/10.1017/S0003055401003100}{\nolinkurl{doi:10.1017/S0003055401003100}}.
\bibitem{r15} C. F. Manski. Identification Problems in the Social Sciences. Harvard University Press, Cambridge, MA, 1995.
\bibitem{r16} D. A. Lawlor, K. Tilling, and G. Davey Smith. Triangulation in aetiological epidemiology. International Journal of Epidemiology, 45(6):1866--1886, 2016. \href{https://doi.org/10.1093/ije/dyw314}{\nolinkurl{doi:10.1093/ije/dyw314}}.
\bibitem{r17} C. Cinelli and C. Hazlett. Making sense of sensitivity: Extending omitted variable bias. Journal of the Royal Statistical Society Series B: Statistical Methodology, 82(1):39--67, 2020. \href{https://doi.org/10.1111/rssb.12348}{\nolinkurl{doi:10.1111/rssb.12348}}.
\bibitem{r18} J. Pearl and E. Bareinboim. External validity: From do-calculus to transportability across populations. Statistical Science, 29(4):579--595, 2014. \href{https://doi.org/10.1214/14-STS486}{\nolinkurl{doi:10.1214/14-STS486}}.
\bibitem{ballesteros} J. Ballesteros-Jerez, J. Mart\'inez-G\'omez, and I. Garc\'ia-Varea. Ontology-guided evidence-compatibility validation for runtime semantic memory maintenance under dynamic evidence. Information Processing \& Management, 64:105406, 2027. \href{https://doi.org/10.1016/j.ipm.2026.105406}{\nolinkurl{doi:10.1016/j.ipm.2026.105406}}.
\bibitem{r19} M. Grüninger and M. S. Fox. Methodology for the design and evaluation of ontologies. In IJCAI Workshop on Basic Ontological Issues in Knowledge Sharing, 1995. URL \url{https://eil.mie.utoronto.ca/wp-content/uploads/enterprise-modelling/papers/gruninger-ijcai95.pdf}.
\bibitem{r20} D. Wiśniewski, J. Potoniec, A. Ławrynowicz, and C. M. Keet. Analysis of ontology competency questions and their formalizations in SPARQL-OWL. Journal of Web Semantics, 59:100534, 2019. \href{https://doi.org/10.1016/j.websem.2019.100534}{\nolinkurl{doi:10.1016/j.websem.2019.100534}}.
\bibitem{r21} B. Motik, P. F. Patel-Schneider, and B. Cuenca Grau, editors. OWL 2 Web Ontology Language: Direct Semantics. World Wide Web Consortium, second edition, 2012. URL \url{https://www.w3.org/TR/2012/REC-owl2-direct-semantics-20121211/}. W3C Recommendation.
\bibitem{hermit} B. Glimm, I. Horrocks, B. Motik, G. Stoilos, and Z. Wang. HermiT: An OWL 2 Reasoner. Journal of Automated Reasoning, 53(3):245--269, 2014. \href{https://doi.org/10.1007/s10817-014-9305-1}{\nolinkurl{doi:10.1007/s10817-014-9305-1}}.
\bibitem{r22} H. Knublauch and D. Kontokostas, editors. Shapes Constraint Language (SHACL). World Wide Web Consortium, 2017. URL \url{https://www.w3.org/TR/2017/REC-shacl-20170720/}. W3C Recommendation.
\bibitem{r23} L. Eisenberg and T. H. Noe. Systemic risk in financial systems. Management Science, 47(2):236--249, 2001. \href{https://doi.org/10.1287/mnsc.47.2.236.9835}{\nolinkurl{doi:10.1287/mnsc.47.2.236.9835}}.
\bibitem{r24} J. Friedland. Estimating Unpaid Claims Using Basic Techniques. Casualty Actuarial Society, 2010. Version 3. \url{https://www.casact.org/sites/default/files/2021-03/5_Friedland.pdf}.
\bibitem{r25} R. Greenwood, A. Landier, and D. Thesmar. Vulnerable banks. Journal of Financial Economics, 115(3): 471--485, 2015. \href{https://doi.org/10.1016/j.jfineco.2014.11.006}{\nolinkurl{doi:10.1016/j.jfineco.2014.11.006}}.
\bibitem{r26} W. E. Diewert. Duality approaches to microeconomic theory. In K. J. Arrow and M. D. Intriligator, editors, Handbook of Mathematical Economics, volume 2, pages 535--599. North-Holland, 1982. \href{https://doi.org/10.1016/S1573-4382(82)02007-4}{\nolinkurl{doi:10.1016/S1573-4382(82)02007-4}}.
\bibitem{r27} R. Sanderson, P. Ciccarese, and B. Young, editors. Web Annotation Data Model. World Wide Web Consortium, 2017. URL \url{https://www.w3.org/TR/2017/REC-annotation-model-20170223/}. W3C Recommendation.
\bibitem{taha} T. Abderrahmane. \textit{D\={i}n al-\d{H}ay\={a}\rq{}}, vol. 1, \textit{U\d{s}\={u}l al-Na\d{z}ar al-I\rq{}tim\={a}n\={i}} [Foundations of the Trusteeship Perspective]. Arab Foundation for Thought and Creativity, Beirut, 2017. ISBN 978-614-8024-16-0.
\bibitem{r28} M. De Ridder, B. Grassi, and G. Morzenti. The hitchhiker's guide to markup estimation: Assessing estimates from financial data. Econometrica, 94(1):137--168, 2026. \href{https://doi.org/10.3982/ECTA22733}{\nolinkurl{doi:10.3982/ECTA22733}}.
\bibitem{r29} J. De Loecker, J. Eeckhout, and G. Unger. The rise of market power and the macroeconomic implications. The Quarterly Journal of Economics, 135(2):561--644, 2020. \href{https://doi.org/10.1093/qje/qjz041}{\nolinkurl{doi:10.1093/qje/qjz041}}.
\bibitem{r30} H. El Kaissi. Strategic Repayment on Graphons: Which Payment Freezes Survive Network Sampling. Working paper, arXiv:2611.38328v1, 27 November 2026. URL \url{https://arxiv.org/abs/2611.38328v1}.
\bibitem{r31} B. Hardy, F. Saffie, and I. Simonovska. Firm-to-firm financial linkages and dollar risk transmission. Journal of Financial Economics, 183:104311, 2026. \href{https://doi.org/10.1016/j.jfineco.2026.104311}{\nolinkurl{doi:10.1016/j.jfineco.2026.104311}}.
\bibitem{r32} National Academies of Sciences, Engineering, and Medicine. Reproducibility and Replicability in Science. National Academies Press, Washington, DC, 2019. \href{https://doi.org/10.17226/25303}{\nolinkurl{doi:10.17226/25303}}.
\bibitem{case-davis} L. W. Davis. The effect of driving restrictions on air quality in Mexico City. Journal of Political Economy, 116(1):38--81, 2008. \href{https://doi.org/10.1086/529398}{\nolinkurl{doi:10.1086/529398}}.
\bibitem{case-baicker} K. Baicker, S. L. Taubman, H. L. Allen, M. Bernstein, J. H. Gruber, J. P. Newhouse, E. C. Schneider, B. J. Wright, A. M. Zaslavsky, and A. N. Finkelstein. The Oregon experiment -- effects of Medicaid on clinical outcomes. New England Journal of Medicine, 368(18):1713--1722, 2013. \href{https://doi.org/10.1056/NEJMsa1212321}{\nolinkurl{doi:10.1056/NEJMsa1212321}}.
\bibitem{case-amiti} M. Amiti, S. J. Redding, and D. E. Weinstein. The impact of the 2018 tariffs on prices and welfare. Journal of Economic Perspectives, 33(4):187--210, 2019. \href{https://doi.org/10.1257/jep.33.4.187}{\nolinkurl{doi:10.1257/jep.33.4.187}}.
\bibitem{case-fajgelbaum} P. D. Fajgelbaum, P. K. Goldberg, P. J. Kennedy, and A. K. Khandelwal. The return to protectionism. Quarterly Journal of Economics, 135(1):1--55, 2020. \href{https://doi.org/10.1093/qje/qjz036}{\nolinkurl{doi:10.1093/qje/qjz036}}.
\end{thebibliography}
\end{document}